\def\PreprintVersion{1}
\ifdefined\PreprintReview\else
\def\CleanRevision{1}
\fi
\documentclass[10pt,twocolumn,letterpaper]{article}

\usepackage[T1]{fontenc}
\ifdefined\PreprintVersion
\usepackage[pagenumbers]{cvpr}
\else
\usepackage[review]{cvpr}
\fi
\usepackage{graphicx}
\usepackage{booktabs}
\usepackage{multirow}
\usepackage{tabularx}
\usepackage{longtable}
\usepackage{colortbl}
\usepackage{float}
\usepackage{placeins}
\usepackage{stfloats}
\ifdefined\PreprintVersion
\usepackage{balance}
\fi
\usepackage{needspace}
\usepackage{amsmath}
\usepackage{amssymb}
\usepackage{xparse}
\usepackage[normalem]{ulem}
\definecolor{cvprblue}{rgb}{0.21,0.49,0.74}
\definecolor{tablehead}{HTML}{E9EDF0}
\definecolor{recordrow}{HTML}{F1F1F1}
\definecolor{adaptrow}{HTML}{E6F4EF}
\definecolor{textscore}{HTML}{0072B2}
\definecolor{answerscore}{HTML}{D55E00}
\definecolor{headscore}{HTML}{009E73}
\definecolor{modeText}{HTML}{E8722C}
\definecolor{modeAnswer}{HTML}{009999}
\definecolor{placeholderred}{HTML}{FFB3B3}
\usepackage[breaklinks,colorlinks,allcolors=cvprblue]{hyperref}
\ifdefined\MainPaperOnly
\AtBeginDocument{\input{build/main_paper_appendix_labels.aux}}
\fi

\newif\ifshowchanges
\ifdefined\CleanRevision\showchangesfalse\else\showchangestrue\fi
\definecolor{revisionred}{HTML}{C40000}

\DeclareRobustCommand{\editdel}[1]{%
    \ifshowchanges\begingroup\hypersetup{allcolors=revisionred}%
        \color{revisionred}\sout{#1}\endgroup\fi
}

\DeclareRobustCommand{\placeholder}[1]{%
    \begingroup\setlength{\fboxsep}{0.65pt}%
    \colorbox{placeholderred}{\color{black}#1}%
    \endgroup
}

\newcommand{\tableformat}{\small\setlength{\tabcolsep}{3pt}\renewcommand{\arraystretch}{1.1}}
\newlength{\numericcolumnwidth}
\newlength{\countcolumnwidth}
\newcolumntype{N}{>{\raggedleft\arraybackslash}p{\numericcolumnwidth}}
\newcolumntype{K}{>{\raggedleft\arraybackslash}p{\countcolumnwidth}}
\newcommand{\numericcolumns}[1]{\settowidth{\numericcolumnwidth}{#1}}

\newcommand{\numericspan}[2]{%
    \settowidth{\dimen0}{#2}%
    \dimen0=\dimexpr(\dimen0-2\tabcolsep*(#1-1))/#1\relax
    \ifdim\dimen0>\numericcolumnwidth\setlength{\numericcolumnwidth}{\dimen0}\fi
}
\newcommand{\methodmark}[1]{\raisebox{0.05ex}{\textcolor{#1}{\normalsize\ensuremath{\bullet}}}\hspace{0.25em}}

\newcommand{\threeevaluationheader}[2]{%
    \multicolumn{#1}{l}{Cohort} & \multicolumn{#2}{c}{LCS} & \multicolumn{#2}{c}{LCS} & \multicolumn{#2}{c}{Diag.} \\
    \multicolumn{#1}{l}{Labels} & \multicolumn{#2}{c}{Radiologist} & \multicolumn{#2}{c}{Report parsing} & \multicolumn{#2}{c}{Report parsing} \\
}
\newcommand{\twoevaluationheader}[2]{%
    \multicolumn{#1}{l}{Cohort} & \multicolumn{#2}{c}{LCS} & \multicolumn{#2}{c}{Diag.} \\
    \multicolumn{#1}{l}{Labels} & \multicolumn{#2}{c}{Report parsing} & \multicolumn{#2}{c}{Report parsing} \\
}
\ExplSyntaxOn
\tl_new:N \l_report_parsing_table_tl
\NewDocumentCommand{\inputreportparsingtable}{m}
 {
  \file_get:nnN { #1.tex } { \ExplSyntaxOff } \l_report_parsing_table_tl
    \regex_replace_all:nnN { Our\s+parsing } { Report\c{space}parsing } \l_report_parsing_table_tl
    \regex_replace_all:nnN { our\s+parsing\s+labels } { report\c{space}parsing\c{space}labels } \l_report_parsing_table_tl
  \tl_use:N \l_report_parsing_table_tl
 }
\ExplSyntaxOff
\ExplSyntaxOn
\NewDocumentEnvironment{fittable}{O{\linewidth} m +b}
 {
  \dim_set:Nn \tabcolsep { 0pt }
  \int_set:Nn \l_tmpa_int { \tl_count:n {#2} }
  \prg_replicate:nn { 4 }
   {
    \hbox_set:Nn \l_tmpa_box { \begin{tabular}{#2} #3 \end{tabular} }
    \dim_add:Nn \tabcolsep { ( #1 - \box_wd:N \l_tmpa_box ) / ( 2 * \l_tmpa_int ) }
   }
  \dim_compare:nNnT { \tabcolsep } < { 1.5pt }
   { \PackageWarning{fittable}{Table~content~nearly~exceeds~the~available~width} }
  \begin{tabular}{#2} #3 \end{tabular}
 }
 { }
\ExplSyntaxOff
\def\confName{CVPR}
\def\confYear{2027}

\title{An Ontology-Guided Chest CT Foundation Model\\with Large-Scale Radiology Report Supervision}
\ifdefined\PreprintVersion
\author{%
    \large
    \mbox{Han Liu}\textsuperscript{1}\quad\mbox{Bogdan Georgescu}\textsuperscript{1}\quad\mbox{Pranjal Sahu}\textsuperscript{1}\quad\mbox{Michael Baumgartner}\textsuperscript{1}\quad\mbox{Ramona Muecke}\textsuperscript{1,2}\\[3pt]
    \mbox{Ankith Guruprasad}\textsuperscript{1}\quad\mbox{Eli Gibson}\textsuperscript{1}\quad\mbox{Ingo Schmuecking}\textsuperscript{1}\quad\mbox{Sasa Grbic}\textsuperscript{1}\quad\mbox{Dorin Comaniciu}\textsuperscript{1}\\[4pt]
    \raisebox{-6pt}[\height][\depth]{\parbox[t]{\textwidth}{\centering\fontsize{9}{11}\selectfont
        \textsuperscript{1}Digital Technology and Innovation, Siemens Healthineers\\[1pt]
        \textsuperscript{2}Department of Radiology, Neuroradiology and Nuclear Medicine,\\
        Johannes Wesling University Hospital Minden, Ruhr University Bochum, Minden, Germany
    }}
}
\hypersetup{%
    pdftitle={An Ontology-Guided Chest CT Foundation Model with Large-Scale Radiology Report Supervision},
    pdfauthor={Han Liu, Bogdan Georgescu, Pranjal Sahu, Michael Baumgartner, Ramona Muecke, Ankith Guruprasad, Eli Gibson, Ingo Schmuecking, Sasa Grbic, Dorin Comaniciu},
    pdfsubject={Chest CT foundation model with ontology-guided radiology report supervision}
}
\else
\author{Anonymous Authors}
\fi

\makeatletter
\g@addto@macro\@maketitle{%
    \noindent\begin{minipage}{\textwidth}
    \centering
    \includegraphics[width=\textwidth]{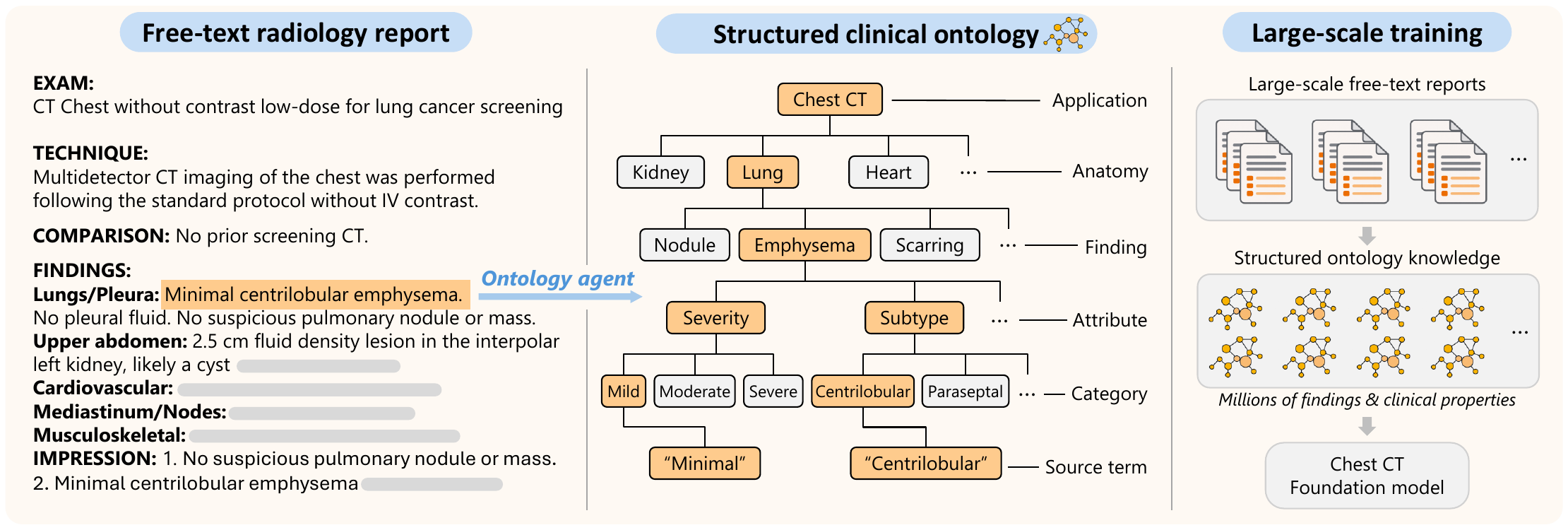}
    \captionof{figure}{\textbf{From free-text reports to large-scale foundation model training.} Routine radiology reports contain detailed clinical descriptions, but their wording and structure vary. We develop an ontology agent that organizes these free-text descriptions into a structured clinical ontology of findings and their clinical properties. For example, ``Minimal centrilobular emphysema'' maps to emphysema in the lung, with mild severity and a centrilobular subtype. The same clinical structure applies across the report collection, producing millions of finding and attribute targets for large-scale CT foundation model training.} 
    \label{fig:ontology}
    \end{minipage}\par
    \vspace{\textfloatsep}
}
\makeatother

\begin{document}
\raggedbottom
\setcounter{topnumber}{3}
\setcounter{bottomnumber}{2}
\setcounter{totalnumber}{4}
\setcounter{dbltopnumber}{1}
\renewcommand{\topfraction}{0.85}
\renewcommand{\bottomfraction}{0.75}
\renewcommand{\dbltopfraction}{0.85}
\renewcommand{\textfraction}{0.12}
\renewcommand{\floatpagefraction}{0.75}
\renewcommand{\dblfloatpagefraction}{0.75}
\maketitle
\AddToHook{para/end}{%
    \ifnum\gluestretchorder\rightskip=0
        \ifdim\baselineskip<13pt
            \parfillskip=0pt plus 0.25\linewidth\relax
        \fi
    \fi
}
\ifdefined\PreprintVersion
\balance
\fi
\begin{abstract}
Routine radiology reports offer abundant supervision for medical foundation models (FMs).
However, free-text reports vary in wording and structure, while alignment between images and full reports leaves finer clinical detail implicit.
We propose a compositional clinical ontology that organizes varied report descriptions into structured clinical knowledge at multiple levels of granularity.
The ontology defines shared clinical categories that provide consistent targets for vision-language pretraining.
We introduce an ontology agent that constructs this ontology from bottom-up report observations and top-down clinical knowledge and guidelines.
Report observations establish the range of clinical properties covered by the reports, while clinical knowledge guides their definitions and category boundaries. 
The ontology then guides joint alignment of image features with reports, anatomy, findings and attributes to learn a unified image representation.
We present a chest CT FM pretrained on about 250K CT images with supervision from 1.7M findings, 1.8M attributes and 12.7M anatomical structures. 
We evaluate the model on three in-house benchmarks comprising about 41K CT images from lung cancer screening and diagnostic cohorts at multiple institutions, with radiologist annotations and report-derived labels. 
Our model substantially outperforms existing CT FMs in finding detection and clinical characterization.
It also leads the public CT-RATE benchmark under frozen-encoder probing. 
These results highlight the value of principled ontology design for learning from routine reports and its potential to build medical FMs at scale. 

\end{abstract}
\ifdefined\PreprintVersion
\clearpage
\nobalance
\fi

\let\templateparagraph\paragraph
\renewcommand{\paragraph}[1]{\par\noindent\textbf{#1}\hspace{0.5em}\ignorespaces}

\section{Introduction}

\label{sec:introduction}

Medical AI models rely on expert annotations that are difficult to produce at scale.
By contrast, radiology reports accumulate in large numbers during routine clinical care and describe imaging findings and disease characteristics.
These large report collections have led to growing interest in medical FMs trained with report supervision~\cite{hamamci2026generalist,blankemeier2026merlin}.

However, free-text radiology reports vary in wording and structure, which makes consistent supervision difficult. Different expressions can describe the same clinical property, while a descriptor's meaning can depend on the finding~\cite{jain2021radgraph}. Existing CT vision-language methods commonly align scans with whole reports~\cite{hamamci2026generalist} or extract observations using predefined finding lists~\cite{khlaut2026jolia}. Whole-report matching leaves fine-grained clinical properties implicit~\cite{yuan2026ctfinebench}, while a finding's presence label does not specify its subtype or severity. For example, ``mild emphysema'' and ``severe emphysema'' share a presence label but require different severity targets. Thus, report supervision needs a shared representation of findings and their reported clinical properties. 

An ontology provides this shared representation by defining findings, their attributes and the clinical categories for each attribute. Expressions with the same clinical meaning map to the same category, while clinically different values define separate targets. This organization makes report descriptions comparable at the levels of finding presence and clinical properties.
Expert-defined ontologies already provide this structure~\cite{yan2019holistic,wu2020ai}, but manual expansion faces two challenges.
First, experts may introduce personal biases into ontology design and overlook clinically relevant categories.
Second, each finding requires time-consuming review of reported properties, synonyms and category boundaries alongside clinical knowledge and guidelines.
These limits make manual ontology construction difficult to scale across many findings and millions of report observations. 

We define a compositional clinical ontology that represents each finding through separately defined attributes, as Figure~\ref{fig:ontology} shows. Category values from these attributes describe the same observation together. The same category can describe observations that differ in other attributes, so shared clinical properties receive consistent targets across reports. We develop an \textbf{\textit{ontology agent}} to construct these categories at scale from (1) bottom-up observations from radiology reports and (2) top-down clinical knowledge from LLMs and available guidelines. Report observations identify the properties to represent, while shared clinical rules define their meanings and category boundaries. Radiologists can optionally refine these definitions for clinical or site preferences. The agent maps report observations to the chosen categories and can remap them when clinical definitions change. These mappings provide consistent finding and attribute targets for vision-language pretraining. 
Based on these targets, we design a vision-language alignment method that learns a unified CT representation from the multi-granular ontology knowledge. We align CT features with reports, anatomy, findings and attributes in a shared image-text space. Our ontology directly defines the clinical comparisons for contrastive learning, through which a unified CT representation learns both finding presence and clinical properties. 

With this approach, we train a chest CT FM on about 250K CT images and evaluate the model on about 41K CT images from lung cancer screening and diagnostic cohorts at multiple institutions, with radiologist annotations and report-derived labels. 
Our model substantially outperforms existing CT FMs in finding detection and clinical characterization across three in-house benchmarks. 
Our model also leads the public CT-RATE benchmark under frozen-encoder probing. 
\mbox{Our contributions are summarized as follows.}

\begin{itemize}
\item \textbf{Ontology agent.} Our ontology agent organizes report observations into canonical finding and attribute categories. This compositional design represents findings through their clinical attributes and defines consistent supervision that can be customized to clinician and site preferences. 
\item \textbf{Ontology-guided multi-level alignment.} We propose a vision-language alignment method that learns a unified CT representation through explicit multi-granular ontology supervision of distinct clinical dimensions. 
\item \textbf{Insights into CT FMs.} Our comparisons and ablations identify the clinical supervision and backbone adaptation choices that improve CT detection and characterization. 
\end{itemize}

\section{Related work}
\label{sec:related_work}

\begin{figure*}[!tbp]
\centering
\includegraphics[width=\textwidth]{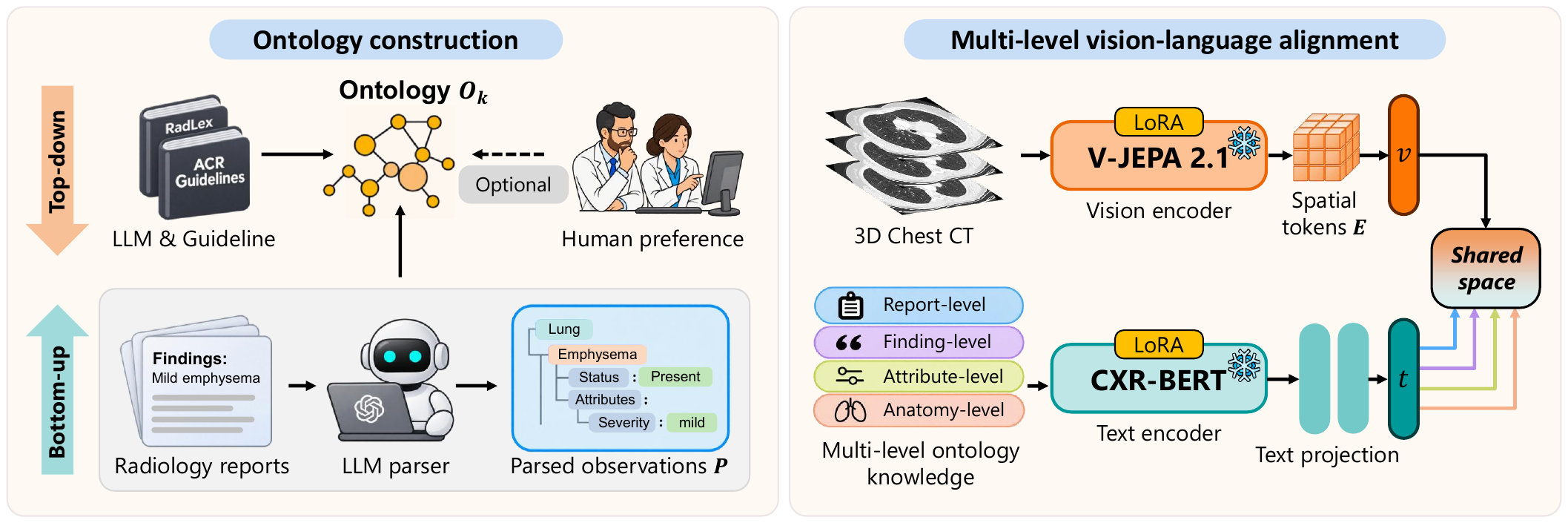}
\caption{\textbf{Left: Ontology construction.} Our ontology agent constructs $\mathcal O_k$ from bottom-up report observations $P$ and top-down clinical knowledge and guidelines. The bottom-up branch captures the clinical properties and values observed in reports. The top-down branch uses clinical knowledge and guidelines to define findings, attributes and category boundaries. Radiologists can optionally customize the ontology for clinical or site preferences. \textbf{Right: Multi-level vision-language alignment.} Joint alignment with reports, anatomy, findings and attributes trains a unified CT representation in a shared image-text space. We use AnyMC3D~\cite{liu2026anymc3d} with pretrained V-JEPA 2.1~\cite{murlabadia2026vjepa21} as the vision encoder and CXR-BERT~\cite{boecking2022making} as the text encoder. Both backbones are frozen, and we train LoRA in both encoders, a pooling query for vision and projection layers for text.} 
\label{fig:training}
\end{figure*}

\paragraph{CT vision-language pretraining.}
\textbf{\textit{Discriminative}} methods learn CT features through contrastive alignment. Early methods such as CT-CLIP~\cite{hamamci2026generalist}, Merlin~\cite{blankemeier2026merlin} and M3D-CLIP~\cite{bai2024m3d} align CT images with whole reports.
CT-GLIP~\cite{lin2024ct}, fVLM~\cite{shui2025large} and RADAR~\cite{zhang2026expert} extend this alignment to organ-level CT features and corresponding report descriptions.
COLIPRI~\cite{wald2025comprehensive} and FlexiCT~\cite{li2026universal} further introduce finding-level alignment alongside report supervision.
ItemizedCLIP~\cite{lyu2026learning} aligns finding statements with local CT features through text-conditioned attention.
Jolia groups the findings by body region for concept-level alignment~\cite{khlaut2026jolia}. 
In contrast, our compositional ontology defines composable learning targets beyond finding concepts, with canonical attribute categories for explicit supervision of distinct clinical dimensions. 
\textbf{\textit{Generative}} methods use CT features and question or instruction text to predict answers~\cite{wu2025towards,bai2024m3d} or reports~\cite{hamamci2026generalist}.
NV-Reason-CT adds radiologist-guided reasoning~\cite{myronenko2026nv}, while HoloCT connects text generation with voxel-level segmentation~\cite{xie2026holoct}.
However, question and answer biases can create language shortcuts in medical VQA~\cite{zhu2025cause,asadi2026mirage}, while predictions can also depend on question wording~\cite{jiang2025knowing}.
In contrast, we train a shared CT representation to score ontology-defined clinical statements directly.

\paragraph{Structured clinical supervision.}
Previous studies use clinical ontologies to structure reports and guide image learning.
Wu et al.~\cite{wu2020ai} construct an anatomically organized chest radiograph ontology through expert-guided vocabulary expansion.
LesaNet~\cite{yan2019holistic} uses label relations to predict body parts, lesion types and attributes of individual CT lesions.
Lumetti et al.~\cite{lumetti2026ontology} use a clinician-designed ontology to predict dental CBCT findings, anatomical locations and clinical properties.
KEPIL~\cite{luo2026kepil} combines knowledge-enriched prompts with report standardization for disease detection.
CoNNS~\cite{lian2026concept} uses the presence, location and characteristics of predefined findings to filter false negatives and select hard negatives.
In contrast, our agent systematically constructs a comprehensive chest CT ontology whose finding and attribute categories directly guide joint vision-language pretraining. 

\section{Ontology agent}
\label{sec:ontology}

A report observation combines finding identity with properties such as subtype, severity and location. We represent these properties as attributes of the same finding, with clinically defined categories for each attribute. For example, \texttt{mild centrilobular emphysema} and \texttt{mild paraseptal emphysema} share the severity category \texttt{mild} but differ in subtype. Similarly, the same emphysema subtype can occur at different severities. Therefore, instead of enumerating a separate compound category for every combination, our compositional ontology expresses clinical variation through shared attribute categories while keeping each value in the context of its finding and attribute. 

\subsection{\texorpdfstring{\mbox{Report parsing}}{Report parsing}}
We first extract findings and their most specific descriptors from each report. These records provide the observations that the ontology agent organizes into attributes and categories for the intended clinical task. 
Let $P$ denote the parsed finding records. GPT-5.2-chat extracts them using a radiologist-defined priority list organized by anatomical region and records all additional reported findings. 
The extraction protocol combines radiologist review with sentence-grounded finding records. 
Each record gives a finding's present, absent or not mentioned status, the radiologist's certainty about whether it is present, raw descriptors and supporting sentences.
We keep findings without report evidence unresolved and leave unreported attributes unspecified. 
The same parsed records can be mapped to different ontology versions. 
Appendix~\ref{app:parsing} details the radiologist review, extraction rules and report examples.

\Needspace{5\baselineskip}
\subsection{\texorpdfstring{\mbox{Ontology construction}}{Ontology construction}}
We build the ontology agent on Claude Opus 5.5. It combines bottom-up report observations with top-down clinical knowledge and guidelines within the chosen scope, as shown in Figure~\ref{fig:training}. 
We expose vocabulary counting, ontology design, mapping and validation as typed tools through the Model Context Protocol (MCP)~\cite{anthropic2024mcp}. Operation-specific instructions define an ordered workflow, with LLM calls for clinical decisions and deterministic code for counting, consistency checks and label generation. 
\par
For each finding $f$, the agent collects a frequency-ranked set $T_f$ of report terms from present parsed observations. 
It uses these observations, clinical context $c$ and available guideline passages $G_f$ to propose a finding definition, attributes and categories $\widehat{\mathcal O}_f=D_{\mathrm{LLM}}(T_f,c,G_f)$. 
Shared rules group expressions with the same clinical meaning and keep appearance, severity and radiologist confidence as distinct properties. Numerical boundaries follow clinical guidelines, established scoring systems or observed value clusters, while RadLex definitions provide terminology. 
Together, these finding-specific designs form the draft ontology $\widehat{\mathcal O}$ for report mapping. The chosen version $\mathcal O_k$ can be this draft, a radiologist-refined version for clinical or site preferences, or an existing curated ontology. 

The agent maps $P$ to finding and attribute labels $Y_k=M(P,\mathcal O_k)$ by finding definition and anatomy, then maps descriptors to target categories. Here $k$ identifies the ontology version. 
A separate LLM pass checks proposed finding matches against the source and target definitions. For present findings at the lowest confidence level, the agent reviews the supporting sentence with the ontology's confounder list and records only alternative diagnoses stated for the same observation. 
Code checks each descriptor mapping against the ontology's allowed categories and single- or multiple-value rules before reusing the decision across reports. 
When clinical definitions change, the agent applies a customized $\mathcal O_2$ to the parsed terms already used for $\mathcal O_1$. 
The mapped finding statuses and attribute values provide the training targets in Section~\ref{sec:method}. 
Appendix~\ref{app:agents} gives the construction and mapping rules, and Appendix~\ref{app:supervision-coverage} gives \mbox{the finding and attribute labels}.
\section{Ontology-guided multi-level alignment}

\label{sec:method}

\subsection{Vision-language alignment}
\label{sec:alignment-setup}
\label{sec:implementation}

We use vision-language alignment with radiology reports to learn a shared CT representation for finding detection and clinical characterization~\cite{radford2021learning,hamamci2026generalist}.

\paragraph{Image encoder.}
We use a V-JEPA 2.1 ViT-B backbone as our CT image encoder~\cite{murlabadia2026vjepa21} with AnyMC3D's LoRA adaptation~\cite{liu2026anymc3d}. 
We choose this backbone because its video-pretrained features benefit 3D CT finding detection (Table~\ref{tab:main-backbone-comparison}). 
We keep the pretrained backbone weights fixed and train low-rank adaptation (LoRA) parameters $\phi_v$ and a pooling query $q$~\cite{hu2021lora}.
For a CT volume $x$, the encoder produces spatial patch tokens $\mathbf E=f_{\mathrm{image}}(x;\phi_v)\in\mathbb R^{N\times d}$, where $N=D_tH_tW_t$ counts patches in the depth, height and width token grid and $d$ is the feature width.
The query $q$ pools tokens across all three spatial dimensions into a global feature: 
\begin{equation}
v(x)=\operatorname{AttnPool}(\mathbf E;q)\in\mathbb R^d.
\label{eq:image-tokens}
\end{equation}

\paragraph{Text encoder.}
We use CXR-BERT's specialized radiology model, pretrained on chest X-ray reports~\cite{boecking2022making}. These reports share anatomy and finding terminology with chest CT. 
The text encoder $f_{\mathrm{text}}(r;\phi_t)$ returns the first-token feature of a report or clinical statement $r$.
Its pretrained weights stay fixed, while $\phi_t$ denotes the trainable LoRA parameters.
Two trainable projection layers $P_1$ and $P_2$ map this feature to the $d$-dimensional shared space:
\begin{equation}
t(r)=P_2\!\left(\operatorname{GELU}\!\left(P_1(f_{\mathrm{text}}(r;\phi_t))\right)\right).
\label{eq:text-features}
\end{equation}


\subsection{\texorpdfstring{Multi-level alignment objectives}{Multi-level alignment objectives}}
\label{sec:pretraining}

Based on our compositional ontology, we learn a unified CT representation by aligning image features with clinical text at the report, anatomy, finding and attribute levels.

\paragraph{Report level.}
We use report-level supervision to learn from the scan's overall clinical description.
We combine the Findings and Impression sections into a description of the current scan (Appendix~\ref{app:report-text}). The text includes current observations, measurements and uncertainty, while excluding comparisons with earlier scans or reports.
For paired image features $v_b=v(x_b)$ and report features $t_b=t(r_b)$, the scores are $s_{bj}=c(v_b,t_j)/\tau_r$, where $c$ denotes cosine similarity and $\tau_r>0$ is learned.
The image-to-report term over $B$ paired examples is $\mathcal L_{\mathrm{i2t}}=-\frac{1}{B}\sum_{b=1}^{B}\log\frac{e^{s_{bb}}}{\sum_{j=1}^{B}e^{s_{bj}}}$, and the reverse term $\mathcal L_{\mathrm{t2i}}$ exchanges image and text.
The standard \mbox{bidirectional InfoNCE~\cite{radford2021learning} objective is}
\begin{equation}
	\mathcal L_r=\frac{\mathcal L_{\mathrm{i2t}}+\mathcal L_{\mathrm{t2i}}}{2}.
\label{eq:report-objective}
\end{equation}

\paragraph{Finding level.}
The finding objective makes presence and absence explicit for each reported finding.
The phrases ``\{finding\}'' and ``no \{finding\}'' encode presence and absence, with embeddings $t_f^+$ and $t_f^-$, respectively~\cite{wald2025comprehensive}.
The label pairs the image with the matching phrase and treats the opposite phrase as negative. 
The phrase logits are $z_{bf}^{\pm}=c(v_b,t_f^{\pm})/\tau_p$, where $\tau_p>0$ is fixed and $z_{bf}^{\star}$ denotes the status-matched logit.
For the report-labeled image-finding pairs $\mathcal P$ in a minibatch $\mathcal B$, the image-text loss is
\begin{equation}
\mathcal L_f=-\frac{1}{|\mathcal P|}
\sum_{(b,f)\in\mathcal P}\log\frac{e^{z_{bf}^{\star}}}{e^{z_{bf}^{+}}+e^{z_{bf}^{-}}}.
\label{eq:finding-objective}
\end{equation}
The softmax probability of presence is the finding score.
Finding-level supervision uses only findings labeled present or absent.
We exclude findings labeled not mentioned because an omission may reflect absence, limited scan coverage or reporting priorities. 

\paragraph{Attribute level.}
We train the CT encoder to predict report-derived categories for each finding-specific attribute. Each recorded categorical value is a positive target, while the other categories of the same attribute serve as negative targets. For example, the categorical loss for nodule attenuation compares the scores for solid, part-solid and other categories. For ordinal attributes such as emphysema severity, the loss also accounts for the order of the clinical grades. 
\par

For each finding-specific attribute, we encode its $K$ category statements, such as ``the \{attribute\} of \{finding\} is \{category\}'', as embeddings $t_k$ and compute logits $z_k=c(v_b,t_k)/\tau_a$, with fixed temperature $\tau_a>0$.
The category probabilities are $\mathbf p=\operatorname{softmax}(\mathbf z)$.
We supervise categorical labels with cross-entropy.
For $K$ ordered categories, BCE compares $u_k=\sum_{j=k}^{K-1}p_j$ with $\mathbf 1[y\geq k]$ at each threshold $k=1,\ldots,K-1$, following threshold-based ordinal learning~\cite{fu2018ordinal}.
We use ordered confidence labels for radiologists' certainty about finding presence, expressed in hedged phrases such as ``possible \{finding\}'' and ``suggestive of \{finding\}''.
We apply the attribute loss $\mathcal L_a$ to every recorded attribute value for each image. 
Appendix~\ref{app:clinical-templates} gives clinical phrases and label handling.
\paragraph{Anatomy level.}
Anatomy supervision teaches spatial patch features to identify the organs they represent, using organ masks and text descriptions.
For patch token $\mathbf e_{bi}$ and organ embedding $t_k$, we compute logits $s_{bik}=c(\mathbf e_{bi},t_k)/\tau_n$, with fixed temperature $\tau_n>0$.
Mask targets share weight equally among overlapping organs and use background elsewhere.
We use cross-entropy $\mathcal L_{\mathrm{patch}}$ for the patch targets and soft Dice $\mathcal L_{\mathrm{Dice}}$ for each organ's sigmoid probabilities $\sigma(s_{bik})$ and binary mask.
Separate organ probabilities allow overlapping masks.
The anatomy loss is $\mathcal L_n=\mathcal L_{\mathrm{patch}}+\lambda_D\mathcal L_{\mathrm{Dice}}$, with weight $\lambda_D$. 
Appendix~\ref{app:anatomy-loss} describes the organ-mask supervision.
\par
\textbf{Joint optimization.}
We combine the four supervision signals in the joint objective
\begin{equation}
\mathcal L=\lambda_r\mathcal L_r+\lambda_f\mathcal L_f
+\lambda_a\mathcal L_a+\lambda_n\mathcal L_n.
\label{eq:joint-objective}
\end{equation}

\section{\texorpdfstring{\mbox{Experiments and results}}{Experiments and results}}

\label{sec:experiments}
\label{sec:cohort-design}
\label{sec:evaluation-metrics}

\setlength{\textfloatsep}{10pt plus 2pt minus 2pt}
\setlength{\dbltextfloatsep}{10pt plus 2pt minus 2pt}
\setlength{\floatsep}{6pt plus 2pt minus 2pt}
\setlength{\dblfloatsep}{6pt plus 2pt minus 2pt}
\setlength{\intextsep}{6pt plus 2pt minus 2pt}
\definecolor{resultrow}{HTML}{DBEAFE}
\newcommand{\resulttableformat}{\fontsize{8}{9}\selectfont\setlength{\tabcolsep}{3pt}\renewcommand{\arraystretch}{1.00}\captionsetup{font=small,skip=3pt}}
\newcommand{\datasetpending}{\placeholder{\textit{[add]}}}
\newcounter{resultpoint}[subsection]
\newcommand{\resultheading}[1]{%
	\stepcounter{resultpoint}%
	\Needspace{3\baselineskip}%
	\paragraph{\Alph{resultpoint}. #1}%
}

\begin{table}[!t]
\centering
\resulttableformat
\caption{\textbf{Chest CT datasets for pretraining and evaluation.} Pretraining counts positive finding instances and their eligible attribute values across CT series. Evaluation counts finding categories. LCS and Diag. denote lung cancer screening and diagnostic CT, respectively.} 
\label{tab:dataset-provenance}
\setlength{\tabcolsep}{2pt}
\renewcommand{\arraystretch}{1.05}
\begin{tabular}{@{}lrrrrr@{}}
\toprule
\multicolumn{6}{@{}l}{\textbf{Pretraining}} \\
\rowcolor{tablehead}
Dataset & Patients & Studies & Series & \shortstack{{}{}Findings} & \shortstack{{}{}Attributes} \\
\midrule
Internal-A & 46,939 & 72,227 & 159,792 & 1,157,053 & 1,193,732 \\
CT-RATE & 19,997 & 24,124 & 47,121 & 280,695 & 290,161 \\
Internal-B & 6,799 & 9,243 & 18,530 & 111,455 & 127,333 \\
Internal-C & 2,790 & 2,790 & 12,185 & 40,528 & 50,634 \\
Internal-D & 3,478 & 5,834 & 11,695 & 74,626 & 84,907 \\
Internal-E & 1,069 & 1,096 & 4,996 & 22,802 & 28,835 \\
\midrule
\rowcolor{recordrow}
Total & 81,072 & 115,314 & 254,319 & 1,687,159 & 1,775,602 \\
\midrule
\multicolumn{6}{@{}l}{\textbf{Evaluation benchmarks}} \\
\rowcolor{tablehead}
Cohort & \multicolumn{2}{c}{Labels} & Studies & Series & Findings \\
LCS & \multicolumn{2}{c}{Radiologist} & 848 & 1,257 & 32 \\
LCS & \multicolumn{2}{c}{Report parsing} & 11,478 & 25,405 & 89 \\
Diag. & \multicolumn{2}{c}{Report parsing} & 6,473 & 15,196 & 93 \\
CT-RATE & \multicolumn{2}{c}{CT-RATE parsing} & 1,564 & 3,002 & 18 \\
\bottomrule
\end{tabular}
\end{table}

\begin{table*}[!t]
\centering
\resulttableformat
\caption{\textbf{Comparison of CT FMs for finding detection.} Year denotes first release. Diag. denotes diagnostic CT. Dots denote \methodmark{modeText}image-text scoring and \methodmark{modeAnswer}question answering. R/F/A/S denote report, finding/concept, attribute and anatomy targets. Blanks indicate unestablished targets. * denotes methods that require segmentation masks during FM inference.} 
\label{tab:native-detection}
\label{tab:clinical-supervision}
\setlength{\tabcolsep}{1.6pt}
\begin{tabularx}{0.98270\textwidth}{>{\raggedright\arraybackslash}X>{\centering\arraybackslash}m{0.037\textwidth}*{4}{>{\centering\arraybackslash}m{0.032\textwidth}}*{9}{>{\raggedleft\arraybackslash}m{0.061\textwidth}}}
\toprule
\multirow{2}{*}{Method} & \multirow{2}{*}{Year} & \multicolumn{4}{c}{Supervision} & \multicolumn{3}{c}{Radiologist $\mid$ LCS} & \multicolumn{3}{c}{Report parsing $\mid$ LCS} & \multicolumn{3}{c}{Report parsing $\mid$ Diag.} \\
\cmidrule(lr){3-6}\cmidrule(lr){7-9}\cmidrule(lr){10-12}\cmidrule(l){13-15}
 & & R & F & A & S & AUC$\uparrow$ & Sens.$\uparrow$ & Prec.$\uparrow$ & AUC$\uparrow$ & Sens.$\uparrow$ & Prec.$\uparrow$ & AUC$\uparrow$ & Sens.$\uparrow$ & Prec.$\uparrow$ \\
\midrule
\methodmark{modeText}CT-CLIP & \shortstack{2024} & $\checkmark$ & & & & 0.569 & 0.024 & 0.205 & 0.579 & 0.036 & 0.324 & 0.625 & 0.053 & 0.278 \\
\rowcolor{recordrow}
\methodmark{modeText}Merlin & \shortstack{2024} & $\checkmark$ & $\checkmark$ & & & 0.565 & 0.026 & 0.184 & 0.564 & 0.050 & 0.320 & 0.613 & 0.073 & 0.297 \\
\methodmark{modeText}fVLM\textsuperscript{*} & 2025 & $\checkmark$ & & & $\checkmark$ & 0.621 & 0.069 & 0.222 & 0.590 & 0.045 & 0.331 & 0.664 & 0.065 & 0.300 \\ 
\rowcolor{recordrow}
\methodmark{modeText}COLIPRI & 2025 & $\checkmark$ & $\checkmark$ & & & 0.623 & 0.072 & 0.261 & 0.668 & 0.105 & 0.386 & 0.727 & 0.110 & 0.381 \\
\methodmark{modeText}SPECTRE & \shortstack{2025} & $\checkmark$ & & & & 0.515 & 0.024 & 0.182 & 0.545 & 0.035 & 0.279 & 0.564 & 0.038 & 0.222 \\
\rowcolor{recordrow}
\methodmark{modeText}Pillar-0 (Chest) & 2025 & $\checkmark$ & & & & 0.605 & 0.052 & 0.210 & 0.621 & 0.045 & 0.322 & 0.713 & 0.080 & 0.314 \\
\methodmark{modeText}ItemizedCLIP & \shortstack{2025} & $\checkmark$ & $\checkmark$ & & & 0.692 & 0.128 & 0.307 & 0.699 & 0.145 & 0.431 & 0.782 & 0.182 & 0.442 \\
\rowcolor{recordrow}
\methodmark{modeText}TotalFM\textsuperscript{*} & 2026 & $\checkmark$ & & & $\checkmark$ & 0.565 & 0.038 & 0.226 & 0.572 & 0.042 & 0.327 & 0.595 & 0.056 & 0.262 \\
\methodmark{modeText}RadFinder & 2026 & $\checkmark$ & $\checkmark$ & & & 0.660 & 0.123 & 0.296 & 0.683 & 0.123 & 0.415 & 0.788 & 0.214 & 0.451 \\
\rowcolor{recordrow}
\methodmark{modeText}FlexiCT & 2026 & $\checkmark$ & $\checkmark$ & & & 0.687 & 0.159 & 0.332 & 0.718 & 0.167 & 0.456 & 0.774 & 0.188 & 0.458 \\
\methodmark{modeText}RADAR+\textsuperscript{*} & 2026 & $\checkmark$ & & & $\checkmark$ & 0.666 & 0.140 & 0.331 & 0.640 & 0.105 & 0.411 & 0.699 & 0.154 & 0.414 \\
\rowcolor{recordrow}
\methodmark{modeText}Jolia & 2026 & $\checkmark$ & $\checkmark$ & & $\checkmark$ & 0.625 & 0.056 & 0.230 & 0.639 & 0.053 & 0.338 & 0.718 & 0.086 & 0.333 \\
\methodmark{modeAnswer}MedGemma 1.5 (4B) & 2026 & $\checkmark$ & $\checkmark$ & $\checkmark$ & $\checkmark$ & 0.584 & 0.057 & 0.245 & 0.617 & 0.075 & 0.377 & 0.673 & 0.100 & 0.362 \\
\rowcolor{recordrow}
\methodmark{modeAnswer}ClinFusion-8B & 2026 & $\checkmark$ & $\checkmark$ & $\checkmark$ & $\checkmark$ & 0.603 & 0.055 & 0.230 & 0.597 & 0.066 & 0.361 & 0.679 & 0.101 & 0.349 \\
\methodmark{modeAnswer}NV-Reason-CT & 2026 & $\checkmark$ & $\checkmark$ & $\checkmark$ & $\checkmark$ & 0.726 & 0.169 & 0.359 & 0.725 & 0.180 & 0.475 & 0.795 & 0.223 & 0.486 \\
\rowcolor{recordrow}
\methodmark{modeAnswer}HoloCT-8B & 2026 & $\checkmark$ & $\checkmark$ & & $\checkmark$ & 0.653 & 0.111 & 0.292 & 0.677 & 0.114 & 0.386 & 0.753 & 0.141 & 0.410 \\
\midrule
\rowcolor{resultrow}
\methodmark{modeText}\shortstack{Ours} & & $\checkmark$ & $\checkmark$ & $\checkmark$ & $\checkmark$ & \textbf{0.853} & \textbf{0.387} & \textbf{0.462} & \textbf{0.895} & \textbf{0.451} & \textbf{0.598} & \textbf{0.928} & \textbf{0.497} & \textbf{0.626} \\
\bottomrule
\end{tabularx}
\end{table*}

\begin{table}[!t]
\centering
\resulttableformat
\caption{\textbf{CT-RATE finding detection.} Mean AUC across 18 findings on 3,002 CT series from the official CT-RATE validation split.} 
\label{fig:ctrate-main-radar}
\label{fig:ctrate-auc-radar}
\label{tab:ctrate-main}
\begingroup
\providecolor{supplementband}{HTML}{F3F5F7}
\providecommand{\ctrateTableFontSize}{8}
\providecommand{\ctrateTableLeading}{9}
\fontsize{\ctrateTableFontSize}{\ctrateTableLeading}\selectfont
\setlength{\tabcolsep}{2pt}
\begin{tabularx}{\linewidth}{>{\raggedright\arraybackslash}X >{\centering\arraybackslash}m{0.15\linewidth} >{\raggedright\arraybackslash}X >{\centering\arraybackslash}m{0.15\linewidth}}
\toprule
\multicolumn{1}{c}{Method} & AUC$\uparrow$ & \multicolumn{1}{c}{Method} & AUC$\uparrow$ \\
\midrule
\rowcolor{supplementband}
DCFormer-SigLIP~\cite{xin2026med3dvlm} & 0.753 & RadFinder~\cite{ging2026learning} & 0.848 \\
CT-CLIP~\cite{hamamci2026generalist} & 0.767 & COLIPRI-CRM~\cite{wald2025comprehensive} & 0.850 \\
\rowcolor{supplementband}
M3D-CLIP~\cite{bai2024m3d} & 0.772 & Jolia~\cite{khlaut2026jolia} & 0.866 \\
Merlin~\cite{blankemeier2026merlin} & 0.785 & Pillar-0 (Chest)~\cite{agrawal2025pillar} & 0.867 \\
\rowcolor{supplementband}
fVLM~\cite{shui2025large} & 0.799 & NV-Reason-CT~\cite{myronenko2026nv} & 0.867 \\
nnFoundation-ViT~\cite{ulrichharsy2026nnfoundation} & 0.813 & FlexiCT~\cite{li2026universal} & 0.871 \\
\rowcolor{supplementband}
VoxelFM~\cite{morenoaguado2026learning} & 0.833 & NV-Reason-CT~\cite{myronenko2026nv}\textsuperscript{*} & 0.871 \\
SPECTRE~\cite{claessens2026scaling} & 0.835 & \cellcolor{resultrow}\textbf{Ours} & \cellcolor{resultrow}\textbf{0.882} \\
\bottomrule
\end{tabularx}
\par\vspace{2pt}
{\raggedright\fontsize{8}{9}\selectfont\noindent * Native VQA. Other entries use probing with frozen FMs.\par}

\endgroup
\end{table}

\paragraph{Dataset.}
\label{sec:dataset}
Our dataset consists of six collections: five internal datasets and public CT-RATE (Table~\ref{tab:dataset-provenance}).
We split each collection into training and test sets by patient so that a patient's studies and reconstructed series stay in the same split.
For CT-RATE, we follow the official training and validation split~\cite{hamamci2026generalist} after excluding non-chest scans.
We pretrain the FM on about 250K chest CT images paired with 115,314 reports, one per study.
These reports provide about 1.69M findings and 1.78M attributes across CT series. 

\par
We evaluate on four benchmarks: three in-house benchmarks for zero-shot finding detection and public CT-RATE for frozen-encoder probing.
The in-house benchmarks with report-derived labels include 25,405 lung cancer screening (LCS) series and 15,196 diagnostic CT series.
Radiologist annotations cover 32 findings in 1,257 series in the other LCS benchmark. On CT-RATE, we use 18 finding labels from the benchmark's report parser and 3,002 chest CT series from its official validation split~\cite{hamamci2026generalist}.
The CT-RATE evaluation tests how well a prediction head adapts frozen features to a different set of labeling rules. 

\paragraph{Compared models.}
Table~\ref{tab:native-detection} summarizes reported training targets and zero-shot detection results for the in-house benchmarks. 
For discriminative methods such as CT-CLIP, Merlin, COLIPRI, Jolia, FlexiCT and RadFinder, we compute cosine similarity between CT and finding-text embeddings with model-specific prompts and pooling. 
For generative methods such as NV-Reason-CT, HoloCT-8B, MedGemma 1.5 and ClinFusion-8B, we score finding presence with the Yes probability from a two-way softmax of first-answer-token Yes/No logits. 
Appendix~\ref{app:comparator-protocol}~specifies each model's image preprocessing, \mbox{prompt formats and scoring rules}. 

\paragraph{\mbox{Evaluation metrics.}}
We report AUC, sensitivity (Sens.) and precision (Prec.) for finding detection.
We average Sens. and Prec. at 98\%, 98.5\% and 99\% specificity to assess detection in a low-false-positive range relevant to clinical use. 
For clinical characterization, we report exact\ match and $\pm1$-grade agreement for severity, accuracy for binary radiologist confidence and categorical AUC for other attributes. 

\subsection{Chest CT finding detection}
\label{sec:detection-comparisons}
\label{sec:model-subgroups}
\label{sec:adaptation-evaluation}

\resultheading{Leading finding detection performance.}
Our FM is the only compared CT FM with mean AUC above 0.85 on each in-house benchmark in Table~\ref{tab:native-detection}. 
On 32 radiologist-labeled LCS findings, AUC is 0.853 versus 0.726 for NV-Reason-CT. 
For these findings, sensitivity is 0.387 versus 0.169 and precision is 0.462 versus 0.359 at high specificity. 
The paired mean AUC gain across all 32 findings is 0.126 [95\% conditional interval 0.102, 0.157] from patient-cluster resampling (Appendix~\ref{app:reference-uncertainty}). 
On 89 report-parsed LCS findings and 93 report-parsed diagnostic CT findings, AUC reaches 0.895 and 0.928, respectively.
These scores exceed those of the next-best model, NV-Reason-CT, by 0.170 and 0.133, with sensitivity gains of 0.271 and 0.274 at high specificity. 


\resultheading{Consistent gains across anatomical regions.}
Our FM achieves the highest mean AUC and sensitivity in each assessed anatomical region on the in-house benchmarks, as shown in Figure~\ref{fig:regional-auc-radar}. 
Specifically, our FM exceeds the regional AUC runners-up on radiologist-labeled LCS, with lung AUC of 0.831 versus 0.807 for RadFinder~\cite{ging2026learning} and heart and vessel AUC of 0.897 versus 0.859 for NV-Reason-CT.
Our FM reaches sensitivity of 0.499 versus 0.341 for RadFinder in the lungs and 0.524 versus 0.256 for NV-Reason-CT in the heart and vessels.
The gains from the lower neck to the upper abdomen demonstrate broad anatomical coverage for finding detection with one shared CT representation (Appendix~\ref{app:comparison-breakdowns}). 

\resultheading{Leading CT-RATE performance with probing.}
The same finding name can denote different presence targets when report parsers apply different clinical criteria or combine findings.
CT-RATE provides 18 binary finding labels from its own report parser~\cite{hamamci2026generalist}. 
For all compared methods, we train MLP heads on 46,384 CT series and train pooling queries only for probes that use patch tokens (Appendix~\ref{app:ctrate-protocol}). 
After excluding non-chest CT images, we evaluate on 3,002 images from the official validation split.
We also report NV-Reason-CT's native VQA result from its original paper~\cite{myronenko2026nv}.
Our FM's probe has the highest mean AUC among the compared frozen probes, at 0.882 versus 0.871 for FlexiCT (Table~\ref{tab:ctrate-main}).
These results demonstrate that our pretrained features transfer effectively to another report-labeling procedure while the FM backbone remains fixed. 

\resultheading{Finding detection without organ-mask dependence.}
RADAR and fVLM use masks to select organ crops or patch features~\cite{zhang2026expert,shui2025large}.
An empty gallbladder mask may reflect cholecystectomy, incomplete CT coverage or segmentation failure.
Therefore, mask absence alone cannot establish organ removal, and a zero score for an unsegmented organ can suppress a finding such as cholecystectomy.
Our whole-volume model scores cholecystectomy directly from CT, reaching AUC 0.993 versus 0.815 for RADAR+ and 0.181 for TotalFM (Table~\ref{tab:organ-dependence}). 

\Needspace{5\baselineskip}
\subsection{\texorpdfstring{\mbox{Clinical characterization}}{Clinical characterization}}
\label{sec:attribute-evaluation}
\label{sec:parsed-evaluation}

We compare our FM with NV-Reason-CT~\cite{myronenko2026nv} on clinical attribute prediction (Table~\ref{tab:main-characterization}).
The comparison covers attributes of findings reported as present on lung cancer screening and diagnostic CT. Appendix~\ref{app:nv-attributes}~details the scoring protocol for each clinical attribute. 

\resultheading{Improved characterization across finding attributes.}
Our FM has higher AUC on all seven shared categorical attributes in both cohorts (Table~\ref{tab:main-characterization}).
Mean AUC is 0.726 versus 0.606 for NV-Reason-CT on LCS and 0.741 versus 0.617 on diagnostic CT.
Across the complete attribute sets, mean AUC is 0.727 for 24 LCS attributes and 0.732 for 26 diagnostic CT attributes. 
Laterality reaches AUC 0.823 and 0.880, and size reaches 0.785 and 0.814 on LCS and diagnostic CT, respectively.
Detailed results for individual attributes are shown in Table~\ref{tab:current-categories}. 


\resultheading{Severity prediction adds detail beyond finding presence.}
Radiologist severity labels cover four findings and include absence.
Exact match requires the predicted grade to equal the reference grade.
On 5,028 radiologist-graded LCS labels, exact match is 0.478, while $\pm1$ agreement is 0.975. 
An absent case predicted as mild still passes the one-grade tolerance.
For emphysema, presence AUC is 0.735, while severity exact match is 0.462 and agreement within one grade is 0.984. 

\begin{table}[!t]
\centering
\resulttableformat
\caption{\textbf{Clinical attribute comparison.}} 
\label{tab:main-characterization}
\setlength{\tabcolsep}{2pt}

\begin{tabular}{@{}l*{4}{>{\centering\arraybackslash}p{0.12\linewidth}}@{}}
\toprule
\multicolumn{1}{c}{\multirow{2}{*}[-2.412pt]{Attribute}} & \multicolumn{2}{c}{NV-Reason-CT} & \multicolumn{2}{c}{Ours} \\
\cmidrule(lr){2-3}\cmidrule(l){4-5}
 & LCS & Diag. & LCS & Diag. \\
\midrule
\rowcolor{tablehead}
\multicolumn{5}{l}{\textit{Accuracy$\uparrow$}} \\
Severity, exact$\uparrow$ & 0.723 & \textbf{0.725} & \textbf{0.751} & 0.695 \\
Severity, $\pm1\uparrow$ & 0.968 & 0.939 & \textbf{0.982} & \textbf{0.952} \\
Confidence & 0.158 & 0.264 & \textbf{0.923} & \textbf{0.893} \\
\midrule
\rowcolor{tablehead}
\multicolumn{5}{l}{\textit{AUC$\uparrow$}} \\
Attenuation & 0.577 & 0.537 & \textbf{0.727} & \textbf{0.644} \\
Chronicity & 0.457 & 0.450 & \textbf{0.562} & \textbf{0.458} \\
Count & 0.575 & 0.624 & \textbf{0.733} & \textbf{0.838} \\
Laterality & 0.787 & 0.804 & \textbf{0.823} & \textbf{0.880} \\
Location & 0.607 & 0.653 & \textbf{0.714} & \textbf{0.784} \\
Size & 0.662 & 0.684 & \textbf{0.785} & \textbf{0.814} \\
Subtype & 0.574 & 0.564 & \textbf{0.737} & \textbf{0.767} \\
\midrule
Mean AUC & 0.606 & 0.617 & \textbf{0.726} & \textbf{0.741} \\
\bottomrule
\end{tabular}

\end{table}

Report-derived severity labels describe present findings, so exact match measures grade prediction within this population.
Exact match is 0.751 on 23,632 LCS labels and 0.695 on 7,260 diagnostic CT labels, while $\pm1$ agreement reaches 0.982 and 0.952. 
A prediction of moderate for every case passes $\pm1$ for every mild, moderate and severe label.
NV-Reason-CT reaches exact match of 0.723 on LCS and 0.725 on diagnostic CT.
It exceeds our model on diagnostic exact match, while our model has higher agreement within one grade in both cohorts.

Disease severity can guide clinical assessment and follow-up.
For example, in lung cancer screening, moderate or severe emphysema can prompt further respiratory assessment~\cite{odowd2023incidental}.
Emphysema assessment has high inter-rater variability, especially at the boundary between absent and mild disease~\cite{barr2012visual,lynch2015ct}.
Therefore, we report $\pm1$-grade agreement alongside exact match to allow for adjacent-grade differences.
A mild-to-severe prediction spans two grades and still counts as an error.
The gap between exact match and $\pm1$ agreement shows that most prediction errors fall between adjacent grades.
Presence AUC assesses finding detection, while grade agreement evaluates disease severity. 


\Needspace{3\baselineskip}
\subsection{Finding localization with MIL}
\label{sec:mil-localization}
\label{sec:fewshot-localization}
We explore how the FM's frozen spatial patch tokens can be used to localize findings in CT images.
For each finding, we train a multiple-instance learning (MIL) head that scores spatial patch tokens and pools their scores into an image-level presence logit, while the FM stays fixed.
We train each head using only the training CT images labeled positive or negative for its finding (Appendix~\ref{app:adapter-heads}).
Presence and available attribute labels jointly supervise the MIL head, whose patch scores can highlight regions associated with the finding. 

\begin{figure}[!t]
\centering
\includegraphics[width=\linewidth]{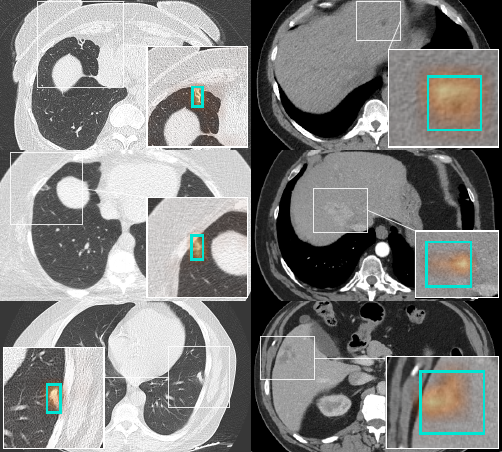}
\caption{\textbf{Finding localization heatmaps.} \textbf{Left column:} Lung scarring. \textbf{Right column:} liver lesion. Teal boxes show radiologist annotations in the zoomed views.} 
\label{fig:spatial-main}
\end{figure}

We place normalized MIL pooling weights on the 3D patch grid to show which spatial tokens receive greater weight.
The heatmaps average these weights across the token depths corresponding to each axial slice, with linear interpolation and scaling to each zoom's peak. 
Figure~\ref{fig:spatial-main} shows these heatmaps for lung scarring and liver lesions on selected training CT images. 
These examples indicate that the 3D patch tokens encode spatial structure for finding-specific localization with lightweight heads. 

\Needspace{5\baselineskip}
\subsection{\texorpdfstring{\mbox{Ablation studies}}{Ablation studies}}
\label{sec:supervision-controls}


In Table~\ref{tab:loss-detection}, we study the effects of adding finding, attribute and anatomy supervision to report alignment, using V-JEPA ViT-B at half the main model's input resolution.
The four models use the same encoder architecture, pooling design and token geometry. Each model is evaluated on the same cases and labels within each benchmark. 

\resultheading{Finding supervision improves detection beyond report alignment.}
We observe higher detection AUC across all three cohorts when finding supervision is added to report alignment (Table~\ref{tab:loss-detection}).
AUC increases from 0.658 to 0.764 on radiologist-labeled LCS, from 0.678 to 0.856 on report-labeled LCS, and from 0.758 to 0.917 on diagnostic CT.
These gains highlight the value of explicit finding-level supervision, even when report-level alignment already includes finding sentences. 

We observe a similar pattern among existing CT FMs.
COLIPRI~\cite{wald2025comprehensive}, FlexiCT~\cite{li2026universal}, ItemizedCLIP~\cite{lyu2026learning} and RadFinder~\cite{ging2026learning} use finding-level supervision.
Across all three cohorts, each has higher mean AUC than CT-CLIP, SPECTRE and Pillar-0, which use report-level supervision (Table~\ref{tab:clinical-supervision}).
On radiologist-labeled LCS, each also has higher AUC than CT-CLIP on at least 23 of the 32 findings. 

\begin{table}[!t]
\centering
\resulttableformat
\caption{\textbf{Ablation study on supervision objectives.} R/F/A/S denote report, finding, attribute and spatial anatomy supervision. Ticks mark the objectives used in each row.} 
\label{tab:loss-detection}
\setlength{\tabcolsep}{2pt}
\begin{tabular}{@{}cccc*{6}{>{\centering\arraybackslash}p{0.091\linewidth}}@{}}
\toprule
\multicolumn{4}{c}{\multirow{2}{*}{Supervision}} & \multicolumn{2}{c}{LCS} & \multicolumn{2}{c}{LCS} & \multicolumn{2}{c}{Diag.} \\
 & & & & \multicolumn{2}{c}{Radiologist} & \multicolumn{2}{c}{Report parsing} & \multicolumn{2}{c}{Report parsing} \\
\cmidrule(lr){5-6}\cmidrule(lr){7-8}\cmidrule(l){9-10}
R & F & A & S & AUC$\uparrow$ & Sens.$\uparrow$ & AUC$\uparrow$ & Sens.$\uparrow$ & AUC$\uparrow$ & Sens.$\uparrow$ \\
\midrule
$\checkmark$ & & & & 0.658 & 0.131 & 0.678 & 0.111 & 0.758 & 0.144 \\
$\checkmark$ & $\checkmark$ & & & 0.764 & 0.257 & 0.856 & 0.346 & 0.917 & 0.432 \\
$\checkmark$ & $\checkmark$ & $\checkmark$ & & 0.777 & 0.258 & 0.869 & 0.376 & 0.913 & 0.441 \\
$\checkmark$ & $\checkmark$ & $\checkmark$ & $\checkmark$ & 0.772 & 0.274 & 0.865 & 0.353 & 0.916 & 0.440 \\
\bottomrule
\end{tabular}
\end{table}

\resultheading{Attribute supervision improves both detection and characterization.}
Compared with report and finding supervision alone, adding attribute supervision raises detection sensitivity at high specificity across all three benchmarks (Table~\ref{tab:loss-detection}).
On radiologist-labeled and report-labeled LCS, finding AUC increases from 0.764 to 0.777 and from 0.856 to 0.869, respectively, a gain of $0.013$ in each evaluation.
On diagnostic CT, sensitivity increases from 0.432 to 0.441, with only a small AUC decrease from 0.917 to 0.913.


Beyond detection, attribute supervision also improves clinical characterization.
Mean categorical AUC increases from 0.582 to 0.715 on LCS and from 0.562 to 0.749 on diagnostic CT (Table~\ref{tab:loss-characterization}).
Severity exact match rises from 0.625 to 0.741 on LCS and from 0.430 to 0.673 on diagnostic CT, with higher radiologist-confidence agreement in both cohorts.
These results show the benefits of joint finding and attribute supervision for learning CT features that encode both finding presence and clinical properties. 

Anatomy supervision enriches the FM's patch tokens with anatomical semantics (Appendix~\ref{app:anatomy-correspondence}), while the finding-detection scores in Table~\ref{tab:loss-detection} remain essentially unchanged. 

\begin{table}[H]
\centering
\resulttableformat
\caption{\textbf{LoRA versus full vision updates (AUC).}} 
\label{tab:main-vision-tuning}
\begin{tabular}{@{}ll*{2}{>{\centering\arraybackslash}p{0.14\linewidth}}@{}}
\toprule
Cohort & Labels & LoRA & Full \\
\midrule
LCS & Report parsing & \textbf{0.818} & 0.804 \\
Diag. & Report parsing & \textbf{0.912} & 0.902 \\
\bottomrule
\end{tabular}
\end{table}

\resultheading{LoRA outperforms full backbone updates.}
Large-scale report supervision motivates revisiting whether to unfreeze the natural-image backbone used by AnyMC3D~\cite{liu2026anymc3d}.
We compare LoRA and full vision updates with DINOv2 ViT-S under report and finding supervision\ (Appendix~\ref{app:vision-tuning}).
LoRA reaches AUC 0.818 versus 0.804 on LCS and 0.912 versus 0.902 on diagnostic CT (Table~\ref{tab:main-vision-tuning}).

Our ViT-B model uses about 2.4M vision LoRA parameters while keeping its original backbone fixed. 
With this compact update, the encoder learns rich visual features for detection and characterization across diverse medical findings.
This suggests that backbones pretrained on natural images and videos already encode general visual features that need only lightweight adaptation to align with rich clinical ontology knowledge.

\resultheading{Video-pretrained features outperform image-pretrained features for CT.}
We compare image-pretrained DINOv2 and video-pretrained V-JEPA ViT-B under ontology-guided multi-level alignment (Appendix~\ref{app:backbone-selection}).
On radiologist-labeled LCS, V-JEPA reaches AUC 0.830 versus 0.820 for DINOv2.
It has higher AUC and high-specificity sensitivity in each evaluation (Table~\ref{tab:main-backbone-comparison}). 
These results suggest that relationships learned across frames in natural videos may transfer to CT slices, with potential benefits for other 3D medical imaging tasks.

\begin{table}[!t]
\centering
\resulttableformat
\caption{\textbf{Vision backbone comparison.}} 
\label{tab:main-backbone-comparison}
\setlength{\tabcolsep}{2pt}
\begin{tabular}{llrrrr}
\toprule
\multirow{2}{*}[-2.40pt]{Cohort} & \multirow{2}{*}[-2.40pt]{Labels} & \multicolumn{2}{c}{DINOv2} & \multicolumn{2}{c}{V-JEPA} \\
\cmidrule(lr){3-4}\cmidrule(l){5-6}
 & & AUC$\uparrow$ & Sens.$\uparrow$ & AUC$\uparrow$ & Sens.$\uparrow$ \\
\midrule
LCS & Radiologist & 0.820 & 0.348 & \textbf{0.830} & \textbf{0.358} \\
LCS & Report parsing & 0.878 & 0.401 & \textbf{0.884} & \textbf{0.422} \\
Diag. & Report parsing & 0.935 & 0.479 & \textbf{0.938} & \textbf{0.500} \\
\bottomrule
\end{tabular}
\end{table}


\section{Conclusion}
\label{sec:conclusion}
\label{sec:limitations}

Routine reports provide supervision for medical FMs at scale when their clinical descriptions become consistent training targets.
Our ontology agent defines these targets for multi-level vision-language pretraining. The learned CT features capture finding presence and clinical properties across anatomical regions. Lightweight heads adapt the model to different report-labeling rules while the pretrained encoder remains fixed. 

\textbf{Limitations and future work.}
First, image-level report parsing groups attributes from multiple lesions or cysts without explicit instance identities.
Instance-level parsing could separate these descriptions and align spatial tokens with each lesion's attributes.
This could improve individual-lesion characterization when several abnormalities appear in one CT image.
Second, our FM uses single-time-point CT and learns from descriptions focused on the current scan.
Longitudinal pretraining could align the same finding across successive scans and learn changes in size, morphology and severity.
Such supervision could extend current-image assessment to disease progression, including lesion enlargement or resolution.
Paired observations could help separate stable abnormalities from new or changing findings in follow-up CT scans.
Third, one FM handles the reconstruction kernels in our training data, although kernels change spatial detail and noise texture.
A dynamic model could adapt to kernel-dependent appearance and combine series within a study.
Such a model could use sharper anatomical detail and smoother low-noise images together for stronger study-level detection. 

\let\paragraph\templateparagraph
\ifdefined\PreprintVersion
\section*{Acknowledgments}
We thank Hanna Kaisa Terinkoski and Maria Alaraasakka for contributing their clinical expertise to the development of the chest CT ontology.
\section*{Disclaimer}
For research purposes only. Not for clinical use. This prototype is still under development and not yet commercially available. Future commercial availability cannot be guaranteed.
\fi
\label{paper:content-end}

\ifdefined\PreprintVersion\else
\clearpage
\section*{LLM Usage Statement}
\label{paper:llm-usage}
We used GPT-5.2-chat for report parsing and MedGemma for the parser comparison.
We used Claude Opus 5.5 for ontology construction, report mapping and qualitative-example preparation, and Qwen3.8-27B for current-scan report-text preparation.
GitHub Copilot, including GPT-6.1 Sol, assisted literature organization, experiment planning, code and figure preparation, and manuscript drafting and language editing.
The authors take full responsibility for the scientific claims, results, references, code, figures and final submission.
\label{paper:llm-usage-end}
\fi

{\small
\bibliographystyle{ieeenat_fullname}
\bibliography{refs}
}
\ifdefined\MainPaperOnly\expandafter\enddocument